\documentclass[11pt]{article}

\usepackage[final]{acl}

\usepackage{times}
\usepackage{latexsym}

\usepackage[T1]{fontenc}

\usepackage[utf8]{inputenc}

\usepackage{microtype}
\usepackage{amsmath}
\usepackage{amssymb}
\usepackage{amsfonts}
\usepackage{xcolor}
\usepackage{colortbl}
\usepackage{multirow}
\usepackage{mathtools}

\usepackage{algorithm}
\usepackage{algorithmic}

\usepackage{graphicx}
\usepackage{booktabs}

\usepackage{inconsolata}

\usepackage{graphicx}

\definecolor{oursbg}{RGB}{236, 242, 255}
\definecolor{gaincolor}{RGB}{0, 150, 0}

\title{Reinforcement Learning for Diffusion LLMs via Energy-Based Gibbs Alignment}

\author{
  Yijia Fan\textsuperscript{1}, 
  Jing Yang\textsuperscript{1}, 
  Mingyu Liu\textsuperscript{1}, 
  Kaitong Cai\textsuperscript{1}, \\
  {\bf Jian Wang}\textsuperscript{2}, 
  {\bf Keze Wang}\textsuperscript{1}\thanks{~~Corresponding authors.}, 
  {\bf Jusheng Zhang}\textsuperscript{1}\footnotemark[1] \\
  \textsuperscript{1}Sun Yat-sen University, 
  \textsuperscript{2}Snap Inc. \\
  \texttt{\{kezewang, jushengzhang88889\}@gmail.com}
}

\begin{document}
\maketitle
\begin{abstract}
Diffusion Large Language Models (dLLMs) have emerged as a promising non-autoregressive paradigm for text generation, offering parallel decoding and bidirectional context modeling. However, aligning dLLMs with reinforcement learning (RL) remains a significant challenge, as the marginal likelihood of sequences in masked diffusion is typically intractable, rendering standard policy gradient methods unstable or computationally prohibitive. In this work, we propose \textbf{Diffusion-Gibbs Alignment (DGA)}, a novel variational framework that reformulates RL for dLLMs as a distribution matching problem. DGA bypasses the explicit computation of log-probabilities by leveraging a learned energy function to model the relative quality of samples. The optimization is decoupled into two stable steps: (1) contrastive energy ranking to capture global reward structures, and (2) weighted diffusion alignment to update the policy via importance sampling. Empirically, at matched rollout budgets DGA achieves the best Pass@1 among dLLM RL methods on Sudoku, Countdown, GSM8K, MATH500 and MBPP, improving over the strongest baseline by up to 34.2 points, while requiring less training time than both Diffu-GRPO and the tree-based d-TreeRPO and using direct sampling at inference. DGA offers a novel variational perspective for dLLM alignment. Our code is available at \url{https://github.com/waltstephen/DGA}.
\end{abstract}

\section{Introduction}

Diffusion Large Language Models (dLLMs) \cite{llada,dlm,dllm2,mmada} have recently emerged as a promising non-autoregressive paradigm for text generation, offering parallel decoding capabilities and flexible bidirectional context modeling unlike their Autoregressive (AR) counterparts \cite{gpt2,llama,qwen}. Concurrently, Reinforcement Learning from Human Feedback (RLHF) \cite{rlhf} and direct RL fine-tuning strategies \cite{ppo,dpo,mcts} have proven instrumental in unlocking the reasoning and alignment capabilities of AR models, as evidenced by the success of models like InstructGPT \cite{rlhf} and DeepSeek-R1 \cite{deepseekR1}. Given this trajectory, a natural and compelling research direction is to extend these powerful reinforcement learning strategies to dLLMs, aiming to combine the structural advantages of diffusion generation with the goal-directed optimization of RL.

However, applying standard RL algorithms to dLLMs presents fundamental challenges. In AR models, the sequence log-probability $\log p_\theta(x|q)$ is trivially decomposable via the chain rule, enabling efficient gradient estimation for methods like PPO \cite{ppo} or GRPO \cite{grpo}. In contrast, for Masked Diffusion Models such as LLaDA \cite{llada}, the marginal likelihood of a sequence requires integrating over all possible permutation paths of the denoising process \cite{diffusion,flowmatching}, rendering the exact computation of $\log p_\theta(x|q)$ intractable. Consequently, the gradient of the log-probability $\nabla_\theta \log p_\theta(x|q)$, a cornerstone of policy gradient methods, cannot be directly accessed. Existing approaches attempt to circumvent this by introducing heavy machinery such as tree-search rollouts \cite{dtreepo} or relying on mean-field approximations \cite{elbo}. These methods often incur significant computational overhead during training and inference. More critically, inaccurate probability estimation can lead to optimization instability.

To address these limitations, we rethink the dLLM policy optimization problem from an energy-based perspective \cite{energy1,energy2,diffusion_energy}. We observe that while the exact log-probability is inaccessible, the \textit{relative quality} of samples can be effectively modeled without normalization constants. This insight allows us to bypass the explicit calculation of $\log p_\theta(x|q)$. Specifically, we propose to leverage a learned energy function to derive sample importance weights $w_i$. We show that weighting the standard masked diffusion loss with these energy-derived weights is mathematically equivalent to performing Empirical Risk Minimization \cite{erm,erm1,erm2} on a reward-reweighted data distribution. This formulation naturally aligns the diffusion model with high-reward regions without requiring the unstable estimation of policy gradients.

Based on this insight, we propose \textbf{Diffusion-Gibbs Alignment (DGA)}, which casts RL for dLLMs as variational distribution matching. 
DGA augments a diffusion policy with a prompt-conditioned residual energy $E_\phi(x,q)$, defining a Gibbs-optimal target
$\pi^*(x|q)\propto p_{\text{prior}}(x|q)\exp(R(x,q)/\tau)$ and a joint policy
$\pi_{\text{joint}}(x|q)\propto p_\theta(x|q)\exp(-E_\phi(x,q))$. 
Minimizing $D_{\text{KL}}(\pi_{\text{joint}}\|\pi^*)$ yields a tractable two-stage procedure: 
(i) learn $E_\phi$ via contrastive ranking within prompt groups, and 
(ii) update $\theta$ with \textit{Weighted Diffusion Alignment} using reweighted samples under the standard diffusion training loop, without evaluating sequence log-probabilities.
Experiments on logical, mathematical and coding benchmarks show that, at the same rollout budget, DGA outperforms prior dLLM-RL baselines on Sudoku (+34.2), Countdown (+17.6), GSM8K (+3.2) and MBPP (+3.1), trains on GSM8K in 7.4 hours versus 9.0 for Diffu-GRPO and 14.5 for d-TreeRPO, and uses plain direct sampling at inference. 
Overall, DGA offers a rigorous and practical route to reliable non-autoregressive reasoning agents.

\section{Related Work}

\paragraph{Diffusion Large Language Models.} 
The landscape of text generation has been long dominated by Autoregressive (AR) Large Language Models (LLMs)  \cite{llama,touvron2023llama2openfoundation,grattafiori2024llama3herdmodels,jiang2023mistral7b}, which generate tokens sequentially. While successful, AR models suffer from high inference latency and a lack of bidirectional context. Recently, Diffusion Large Language Models (dLLMs), particularly Masked Diffusion Models (MDMs) such as LLaDA  \cite{llada}, have emerged as a powerful non-autoregressive alternative. By modeling text generation as a denoising process, dLLMs enable parallel decoding and flexible bidirectional editing. However, unlike AR models where the likelihood is exactly decomposable via the chain rule, the marginal likelihood in dLLMs involves marginalizing over all possible denoising paths, making exact probability computation and subsequent optimization non-trivial.

\paragraph{Reinforcement Learning for LLM Alignment.} 
Aligning LLMs with human preferences via Reinforcement Learning (RL) has become a standard paradigm, exemplified by Reinforcement Learning from Human Feedback \cite{rlhf}. Standard algorithms like PPO \cite{ppo} and DPO \cite{dpo} rely on the efficient calculation of log-probabilities or their gradients. For dLLMs, several recent works have attempted to bridge this gap. Approaches like d-TreeRPO \cite{dtreepo} employ tree-search rollouts to estimate structural advantages, while others like Diffu-GRPO \cite{Diffu-GRPO} and VRPO \cite{vrpo} utilize mean-field approximations or proxy probabilities. Despite their progress, these methods often incur heavy computational overhead or rely on inaccurate gradient estimates in the diffusion space.

\paragraph{Energy-Based Guidance in Diffusion.} 
Diffusion models are inherently connected to score-matching and energy-based models (EBMs) \cite{ebm1,ebm2}. Guiding diffusion processes via external energy functions or classifiers has been widely explored in the image domain for controllable generation \cite{energydiff1,energydiff2}. In the context of alignment, the control-as-inference framework \cite{con1} views the optimal policy as a Gibbs distribution reweighted by a reward-derived energy function. Recent works have explored using GFlowNets \cite{gflownets} or reward-weighted regression to bypass explicit policy gradients. Our work, DGA, builds on this intuition by introducing a learned energy function $E_\phi(x, q)$ as a residual corrector to the dLLM. By reformulating the RL problem as a variational distribution matching task, we eliminate the need for intractable log-likelihood gradients and provide a stable, efficiency-focused alignment framework.

\section{Method}
\label{sec:method}

We introduce Diffusion-Gibbs Alignment (DGA), a principled framework for aligning diffusion large language models (dLLMs) with differentiable or non-differentiable reward functions. We reformulate policy optimization as a variational distribution matching problem: a parameterized joint distribution is trained to approximate an optimal Gibbs distribution induced by task rewards. We tackle the resulting intractable matching via coordinate ascent, decoupling the optimization into (i) preference learning through contrastive energy ranking and (ii) policy optimization through weighted diffusion alignment.

\subsection{Variational Alignment via Gibbs Distributions}
\label{subsec:variational}

Consider a prompt distribution $q \sim \mathcal{Q}$ and a diffusion policy $p_\theta(x|q)$ that generates a complete response trajectory $x \in \mathcal{X}$. Our goal is to align $p_\theta$ so as to maximize a reward signal $R(x, q)$. Following the control-as-inference view, we define the optimal target policy $\pi^*$ as a Gibbs distribution, which reweights a prior distribution (or the initial policy) $p_{\text{prior}}(x|q)$ by the exponentiated reward:
\begin{equation}
\label{eq:target_policy}
\pi^*(x|q) = \frac{1}{Z^*(q)} p_{\text{prior}}(x|q) \exp\left(\frac{R(x,q)}{\tau}\right),
\end{equation}
where $\tau > 0$ is a temperature hyperparameter and $Z^*(q)$ is the partition function for the optimal policy.

To approximate this target, we introduce a parameterized joint policy $\pi_{\text{joint}}$ defined by augmenting the current diffusion model $p_\theta$ with a learnable energy function $E_\phi(x, q)$. The energy acts as a residual correction to the base probability:
\begin{equation}
\label{eq:joint_policy}
\pi_{\text{joint}}(x|q; \theta, \phi) = \frac{1}{Z_{\text{joint}}(q)} p_\theta(x|q) \exp\left(-E_\phi(x, q)\right),
\end{equation}
where $Z_{\text{joint}}(q) = \int p_\theta(x|q) \exp(-E_\phi(x, q)) dx$ is the (intractable) partition function of the joint policy.

We aim to minimize the Kullback-Leibler (KL) divergence between the parameterized joint policy and the optimal target policy:
\begin{equation}
\label{eq:objective_kl}
\min_{\theta, \phi} \mathcal{L}_{\text{KL}}(\theta, \phi) = \mathbb{E}_{q \sim \mathcal{Q}} \left[ D_{\text{KL}}(\pi_{\text{joint}}(\cdot|q) \,\|\, \pi^*(\cdot|q)) \right].
\end{equation}
Directly minimizing Eq.~\eqref{eq:objective_kl} is challenging due to the normalizing constants. However, we can transform this reverse-KL minimization into an equivalent variational maximization objective.

\begin{figure*}[t]
    \centering
    \includegraphics[width=0.8\textwidth]{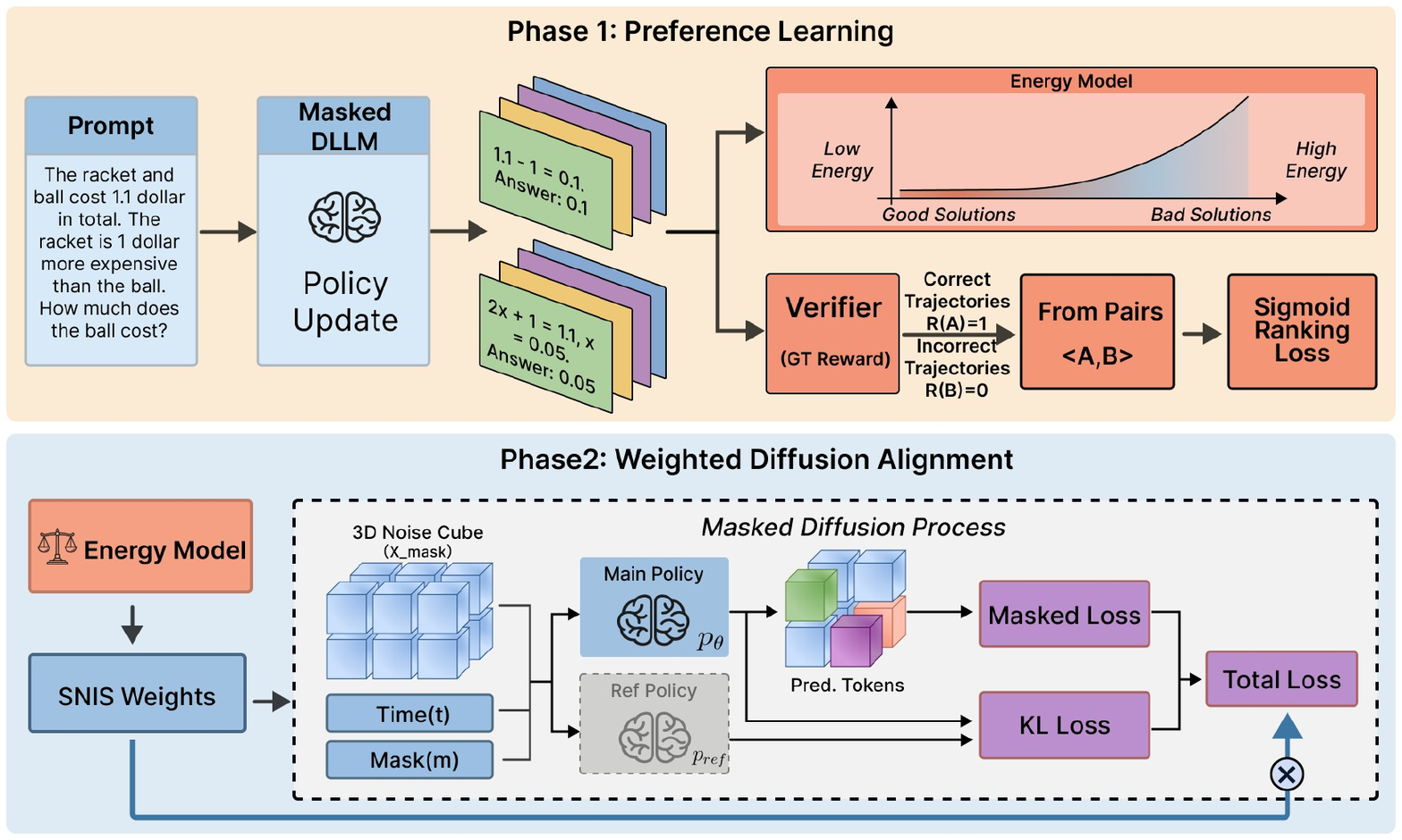} 
    \caption{\textbf{Overview of the Diffusion-Gibbs Alignment (DGA) framework.} Phase 1 (top) performs preference learning via contrastive energy ranking to approximate the reward landscape. Phase 2 (bottom) executes policy optimization by aligning the masked diffusion process with importance-weighted gradients derived from the learned energy model.}
    \label{fig:dga_framework}
\end{figure*}

\textbf{Proposition 1.} \textit{Minimizing the reverse KL divergence in Eq.~\eqref{eq:objective_kl} is equivalent to maximizing the following variational objective $\mathcal{J}(\theta, \phi)$, up to a constant independent of $\theta$ and $\phi$:}
\begin{equation}
\label{eq:prop1_J}
\scalebox{0.6}{$
\begin{aligned}
\mathcal{J}(\theta, \phi)
&= \mathbb{E}_{q \sim \mathcal{Q}}
\left[ \mathbb{E}_{x \sim \pi_{\text{joint}}}
\left[ \log \frac{\pi^*(x\mid q)}{\pi_{\text{joint}}(x\mid q)} \right] \right] \\
&= \mathbb{E}_{q \sim \mathcal{Q}} \Bigg[
\mathbb{E}_{x \sim \pi_{\text{joint}}} \bigg[
\frac{R(x,q)}{\tau} + \log \frac{p_{\text{prior}}(x\mid q)}{p_\theta(x\mid q)}
+ E_\phi(x,q)
\bigg]
+ \log Z_{\text{joint}}(q) - \log Z^*(q)
\Bigg].
\end{aligned}
$}
\end{equation}

\textit{Proof Sketch.} Expanding the KL definition, we have
$D_{\text{KL}}(\pi_{\text{joint}} \| \pi^*) = \mathbb{E}_{\pi_{\text{joint}}} [\log \pi_{\text{joint}} - \log \pi^*]$.
Substituting Eq.~\eqref{eq:target_policy} and Eq.~\eqref{eq:joint_policy}, we obtain:
\begin{equation}
\begin{split}
\log \pi_{\text{joint}} - \log \pi^* &= \left( \log p_\theta - E_\phi - \log Z_{\text{joint}} \right) \\
&\quad - \left( \log p_{\text{prior}} + \frac{R}{\tau} - \log Z^* \right).
\end{split}
\end{equation}
Since $\log Z^*(q)$ is constant with respect to $(\theta, \phi)$, minimizing the expectation of the above expression is equivalent to maximizing $\mathcal{J}(\theta, \phi)$. Crucially, $\log Z_{\text{joint}}(q)$ depends on both $\theta$ and $\phi$, so optimization is non-trivial. We therefore adopt a Coordinate Ascent strategy, alternating between updating $\phi$ (Preference Learning) and $\theta$ (Policy Optimization).

\subsection{Preference Learning via Contrastive Energy Ranking}
\label{subsec:energy}

In the first phase of coordinate ascent, we fix the policy parameters $\theta$ and update the energy parameters $\phi$. A common pitfall is to differentiate only the explicit terms in Eq.~\eqref{eq:prop1_J} while treating the sampling distribution $\pi_{\text{joint}}$ as fixed. Doing so yields the seemingly ``self-canceling'' expression because
\begin{equation}
\scalebox{0.85}{$
\begin{aligned}
\nabla_\phi \log Z_{\text{joint}}(q)
&= \nabla_\phi \log \int p_\theta(x\mid q)\exp\!\bigl(-E_\phi(x,q)\bigr)\,dx \\
&= -\mathbb{E}_{x\sim\pi_{\text{joint}}}\!\left[\nabla_\phi E_\phi(x,q)\right].
\end{aligned}
$}
\end{equation}

However, this cancellation is \emph{not} a correct gradient of $\mathcal{J}$, because $\pi_{\text{joint}}(\cdot|q;\theta,\phi)$ itself depends on $\phi$ through Eq.~\eqref{eq:joint_policy}. Formally, differentiating an expectation under a $\phi$-dependent distribution must include a score-function term:
\begin{equation}
\label{eq:score_identity}
\scalebox{0.8}{$
\begin{aligned}
\nabla_\phi \mathbb{E}_{x\sim\pi_{\text{joint}}}\!\left[f(x,\phi)\right]
&=
\mathbb{E}_{x\sim\pi_{\text{joint}}}\!\left[\nabla_\phi f(x,\phi)\right] \\
&\quad+
\mathbb{E}_{x\sim\pi_{\text{joint}}}\!\left[f(x,\phi)\nabla_\phi \log \pi_{\text{joint}}(x\mid q)\right].
\end{aligned}
$}
\end{equation}

Applying Eq.~\eqref{eq:score_identity} to Eq.~\eqref{eq:prop1_J} shows that the full gradient $\nabla_\phi \mathcal{J}$ contains additional terms involving $\nabla_\phi \log \pi_{\text{joint}}$ and therefore does \emph{not} trivially vanish. In practice, directly optimizing $\phi$ via Eq.~\eqref{eq:prop1_J} is still difficult because it requires (i) sampling from $\pi_{\text{joint}}$ and (ii) handling the partition function effects inside $\log \pi_{\text{joint}}$, both of which are intractable for large-scale dLLMs.

Instead, we interpret $E_\phi$ as a discriminator / preference model and circumvent explicit partition-function estimation by learning from \emph{pairwise preferences}. For a given prompt $q$, we sample a set of trajectories $\{x_i\}_{i=1}^K$ from the current policy and obtain their rewards $R_i$. We then construct preference pairs $\mathcal{P}(q)=\{(i,j)\mid R_i>R_j\}$. Assuming the preference probability follows a Bradley--Terry model parameterized by energy differences:
\begin{equation}
\label{eq:bt_model}
P(x_i \succ x_j | q) = \sigma\left( \frac{E_\phi(x_j, q) - E_\phi(x_i, q)}{\beta} \right),
\end{equation}
where $\sigma$ is the sigmoid function and $\beta$ is a scaling factor, we optimize $\phi$ by minimizing the negative log-likelihood of the preference data:
\begin{equation}
\label{eq:loss_energy}
\begin{split}
\mathcal{L}_{\text{Energy}}(\phi) &= - \mathbb{E}_{q \sim \mathcal{Q}} \mathbb{E}_{(i,j) \in \mathcal{P}(q)} \Bigg[ \\
&\quad \log \sigma\left( \frac{E_\phi(x_j, q) - E_\phi(x_i, q)}{\beta} \right) \Bigg].
\end{split}
\end{equation}
Minimizing Eq.~\eqref{eq:loss_energy} aligns the energy landscape with the reward structure such that lower energy corresponds to higher reward, i.e., $E_\phi(x,q) \approx -R(x,q) + c(q)$ up to scale. This ranking formulation is shift-invariant, meaning it avoids explicit dependence on the partition function $Z_{\text{joint}}(q)$ by considering only relative energy differences. Furthermore, this objective can be viewed as extracting a verifiable reward signal into a differentiable scalar, enabling stable downstream policy optimization.

\subsection{Policy Optimization via Weighted Diffusion Alignment}
\label{subsec:policy}

In the second phase, we fix the energy model $\phi$ and update the diffusion policy $\theta$ to maximize $\mathcal{J}(\theta, \phi)$. Since $\pi_{\text{joint}}$ itself depends on $\theta$, the score-function term of Eq.~\eqref{eq:score_identity} (with $\theta$ in place of $\phi$) must be kept; the explicit terms cancel against $\nabla_\theta \log Z_{\text{joint}}(q)$, and the gradient becomes:

\begin{equation}
\label{eq:theta_obj_raw}
\scalebox{0.85}{$
\nabla_\theta \mathcal{J} = \mathbb{E}_{q}\,\mathbb{E}_{x \sim \pi_{\text{joint}}}\!\left[\bigl(g(x,q)-\bar g(q)\bigr)\nabla_\theta \log p_\theta(x\mid q)\right],
$}
\end{equation}
where $g(x,q)=\frac{R(x,q)}{\tau}+\log\frac{p_{\text{prior}}(x\mid q)}{p_\theta(x\mid q)}+E_\phi(x,q)$ and $\bar g(q)=\mathbb{E}_{\pi_{\text{joint}}}[g]$.

Since sampling exactly from $\pi_{\text{joint}}$ is intractable, we employ Self-Normalized Importance Sampling (SNIS) using the current policy $p_{\theta_{\text{old}}}$ as the proposal distribution. For a prompt $q$ we draw a group of $K$ candidates $\{x_i\}_{i=1}^K \sim p_{\theta_{\text{old}}}(\cdot|q)$ and score each of them with
\begin{equation}
\label{eq:score}
S_i = R(x_i,q) + w_f F(x_i) - \lambda_E\, z_i,
\end{equation}
where $F$ is a small format term, $w_f$ its weight, and $z_i$ is the group-centred energy $E_\phi(x_i,q)$ divided by the global standard deviation of the energies. $S_i$ is a practical surrogate for $g$, in which the energy acts as a reward-aligned shaping term. The self-normalized Gibbs weights of the group are
\begin{equation}
\label{eq:snis_weights}
w_i = \frac{\exp(S_i/\eta)}{\sum_{j=1}^K \exp(S_j/\eta)}, \quad
A_i = K w_i - 1 \approx \frac{S_i - \bar{S}}{\eta},
\end{equation}
where $\bar{S}$ is the group mean and the right-hand side is the first-order form of the centred weight $A_i$ for large $\eta$, which we use in practice. With $\lambda_E=w_f=0$, $w_i$ are the SNIS weights of $\pi^*$ under proposal $p_{\text{prior}}=p_{\theta_{\text{old}}}$ with $\eta=\tau$. The gradient in Eq.~\eqref{eq:theta_obj_raw} can then be approximated by reweighting the gradient of the log-likelihood with the centred weights $A_i$:
\begin{equation}
\label{eq:grad_theta}
\nabla_\theta \mathcal{J}_\theta \approx \mathbb{E}_{q} \frac{1}{K}\sum_{i=1}^K A_i \nabla_\theta \log p_\theta(x_i|q).
\end{equation}

However, for Masked Diffusion Models (MDMs) such as LLaDA, the exact log-probability $\log p_\theta(x|q)$ involves integrating over all decoding permutations $\pi \in S_L$, which is computationally intractable:
\begin{equation}
p_\theta(x|q) = \mathbb{E}_{\pi \sim \mathrm{Unif}(S_L)} \left[ \prod_{l=1}^{L} p_\theta(x_{\pi_l} \mid x_{\pi_{<l}}, q) \right],
\end{equation}
where $L$ is the response length.
To resolve this, we propose \textit{Weighted Diffusion Alignment}. We observe that the standard diffusion training loss $\mathcal{L}_{\text{MDM}}$ (masked cross-entropy, the negative ELBO) provides a practical surrogate for the intractable marginal likelihood. In particular, we optimize a weighted diffusion objective:
\begin{equation}
\label{eq:surrogate_align}
\resizebox{\linewidth}{!}{%
$\displaystyle \min_\theta \mathcal{L}_{\text{Align}}(\theta) =
\mathbb{E}_{q} \sum_{i=1}^K \tilde{A}_i \cdot \mathbb{E}_{t, m} \left[ \mathcal{L}_{\text{MDM}}(x_i, q, t, m; \theta) \right]$
}
\end{equation}
where $\mathcal{L}_{\text{MDM}}$ is the loss computed on masked tokens $m$ at timestep $t$ (with $t \sim U(0,1)$ and $m \sim p_{\text{mask}}(t)$, applied block-wise as in semi-autoregressive decoding) and $\tilde{A}_i$ is the clipped weight defined below. For candidates with $\tilde{A}_i \ge 0$ the loss is the negative ELBO; for candidates with $\tilde{A}_i < 0$, lowering their likelihood through a lower bound alone can be achieved by loosening the bound, so we use an equal mix of the ELBO and an evidence upper bound (EUBO) estimate. By optimizing Eq.~\eqref{eq:surrogate_align}, we push the probability mass of $p_\theta$ toward regions with lower energy (higher reward) without explicitly computing the intractable marginal $\log p_\theta(x|q)$.

\subsection{Practical Implementation: Trust Regions and Algorithm}
\label{subsec:implementation}

To keep the policy close to a reference model, DGA supports a local trust region. Unlike autoregressive models where KL divergence is computed over the entire sequence, we impose a masked KL penalty computed only at the denoising positions of the current timestep $t$. The regularized objective is:
\begin{equation}
\label{eq:final_loss}
\begin{split}
\mathcal{L}_{\text{Total}}(\theta) &= \sum_{i=1}^K \tilde{A}_i\, \mathcal{L}_{\text{MDM}}(x_i, \dots) \\
&\quad + \lambda \sum_{i=1}^K D_{\text{KL}}^{\text{masked}}\bigl(p_\theta(\cdot|x_{i,t}^{\text{mask}}) \,\|\, p_{\theta_{\text{ref}}}(\cdot|x_{i,t}^{\text{mask}})\bigr),
\end{split}
\end{equation}
where $D_{\text{KL}}^{\text{masked}}$ measures the divergence between the current policy and the reference model on the predicted distributions for masked tokens. Because the weights are centred within each group and the energy term is bounded, the update is already local; our main experiments use $\lambda = 0$, and Table~\ref{tab:ablation} reports $\lambda = 0.05$.

Additionally, to control the variance of the weights, we apply weight clipping in two places. The normalized energy is clipped to $z_i \in [-c, c]$ with $c = 2.5$, and the verifier keeps sign authority over each weight:
\begin{equation}
\label{eq:clipping}
\tilde{A}_i =
\begin{cases}
\max(A_i, 0), & R_i > \bar{R},\\
\min(A_i, 0), & R_i < \bar{R},\\
A_i, & R_i = \bar{R},
\end{cases}
\end{equation}
where $\bar{R}$ is the group mean reward. The energy therefore only reshapes weight magnitudes within each verdict, and it provides the only learning signal in groups whose rollouts receive identical rewards. We monitor the Effective Sample Size $\text{ESS} = 1 / \sum_i w_i^2$ of the Gibbs weights. The complete training procedure is summarized in Algorithm~\ref{alg:dga}.

\begin{algorithm}[tb]
   \caption{Diffusion-Gibbs Alignment (DGA)}
   \label{alg:dga}
\begin{algorithmic}
   \STATE {\bfseries Input:} Prompt distribution $\mathcal{Q}$, Base Policy $\theta$, Energy Model $\phi$, Reference $\theta_{\text{ref}}$.
   \STATE {\bfseries Hyperparameters:} Rollout $K$, Temp $\eta, \beta$, Energy scale $\lambda_E$, Format weight $w_f$, Clip $c$, Trust $\lambda$, Inner steps $\mu$.
   \FOR{iteration $n=1$ {\bfseries to} $N$}
       \STATE \textbf{// Step 1: Exploration \& Ranking}
       \STATE Sample prompts $q \sim \mathcal{Q}$.
       \STATE Generate trajectories $\{x_i\}_{i=1}^K \sim p_{\theta_{\text{old}}}(\cdot|q)$.
       \STATE Compute rewards $R_i = \text{Verifier}(x_i, q)$.
       \STATE Compute energies $e_i = E_\phi(x_i, q)$.
       \STATE Update $\phi$ via pairwise ranking loss $\mathcal{L}_{\text{Energy}}$ (Eq.~\eqref{eq:loss_energy}).

       \STATE \textbf{// Step 2: Weighting \& Alignment}
       \STATE Compute scores $S_i$ (Eq.~\eqref{eq:score}) with $z_i=\mathrm{clip}\bigl((e_i-\bar e)/\mathrm{std}(e),-c,c\bigr)$.
       \STATE Compute centred Gibbs weights $A_i$ (Eq.~\eqref{eq:snis_weights}).
       \STATE Apply sign clipping to obtain $\tilde{A}_i$ (Eq.~\eqref{eq:clipping}).
       \FOR{inner step $1$ {\bfseries to} $\mu$}
       \STATE Sample time $t \sim U(0,1)$ and block-wise mask $m$.
       \STATE Update $\theta$ by minimizing $\mathcal{L}_{\text{Total}}$ (Eq.~\eqref{eq:final_loss}).
       \ENDFOR
       \STATE Set $\theta_{\text{old}} \leftarrow \theta$.
   \ENDFOR
\end{algorithmic}
\end{algorithm}

\section{Experiments}
\label{sec:experiments}

In this section, we empirically validate the effectiveness of \textbf{Diffusion-Gibbs Alignment (DGA)} by comparing it against state-of-the-art reinforcement learning algorithms for diffusion large language models (dLLMs). We aim to demonstrate that DGA achieves strong performance across diverse reasoning and generation tasks without test-time tree search.

\subsection{Experimental Setup}
\label{subsec:setup}

\textbf{Models and Baselines.} 
We follow the experimental settings of d-TreeRPO \cite{dtreepo} and use \texttt{LLaDA-8B-Instruct} \cite{llada} as the base model for all experiments. We compare DGA against a comprehensive suite of dLLM RL baselines, including \textbf{Diffu-GRPO} \cite{Diffu-GRPO}, \textbf{VRPO}  \cite{vrpo}, \textbf{wd1} \cite{wd1}, and \textbf{d-TreeRPO} \cite{dtreepo}. Diffu-GRPO, wd1 and d-TreeRPO are trained with their official implementations and hyperparameters on the same training data as DGA, under the same rollout budget per task (GSM8K 61,440, MATH 52,736, Countdown 38,400, Sudoku 45,568 and code 15,360 completed rollouts); for each method we select the checkpoint with the best accuracy on a held-out development split. VRPO is evaluated from its public checkpoint (LLaDA-1.5).
Consistent with prior works, we employ LoRA \cite{lora} fine-tuning with rank $r=128$ and alpha $\alpha=64$. For DGA, the energy model $\phi$ shares the policy backbone, with its own LoRA adapter ($r=32$) and an MLP head on mean-pooled hidden states of the completion; the energy enters the weights after 10 iterations. DGA uses $K=8$ rollouts per prompt, 256 rollouts per iteration and $\mu=4$ inner updates per iteration. Sudoku is scored per cell, so DGA assigns the weights of Eq.~\eqref{eq:clipping} per cell and samples shared-prefix rollouts (4 prefixes with 4 completions each). Training runs on NVIDIA B200 GPUs.

\textbf{Benchmarks and Metrics.} 
We evaluate performance on six challenging benchmarks categorized into three domains:
(1) \textbf{Logical Reasoning}: \textit{Sudoku} (4$\times$4) and \textit{Countdown}, following the settings in d-TreeRPO \cite{dtreepo} to test strict constraint satisfaction;
(2) \textbf{Mathematical Reasoning}: \textit{GSM8K} \cite{cobbe2021gsm8k} and \textit{Math500} \cite{MATH500}, assessing multi-step reasoning capabilities;
(3) \textbf{Code Generation}: To further evaluate the generalization capability of DGA beyond standard reasoning tasks, we introduce \textit{HumanEval} \cite{humaneval} and \textit{MBPP} \cite{MAPP}, training on KodCode-Light-RL-10K with a reward of passing all unit tests. This represents a more challenging setting for dLLMs than previous works.
All models are evaluated using \textbf{Pass@1} accuracy with greedy decoding, block length 32 and a number of denoising steps equal to half the generation length. We report results under two generation lengths: 256 and 512 tokens (where applicable).

\subsection{Main Results}
\label{subsec:main_results}

Table~\ref{tab:main_results} presents the performance comparison of DGA with existing dLLM RL methods. 
\textbf{DGA achieves the best results on Sudoku, Countdown, GSM8K, Math500 (256) and MBPP.} 
On the constrained logical tasks, the gains are largest: DGA reaches \textbf{91.6\%} on Sudoku and \textbf{76.6\%} on Countdown, outperforming the strongest baseline, wd1, by \textbf{34.2} and \textbf{17.6} points. This indicates that the energy-based guidance effectively captures the discrete constraints of the reward landscape.

DGA also improves mathematical reasoning and code generation. On \textbf{GSM8K}, DGA achieves \textbf{82.9\%} and \textbf{83.4\%} at 256 and 512 tokens, ahead of the best baselines by \textbf{3.2} and \textbf{2.1} points, and on \textbf{Math500} it reaches \textbf{36.6\%} at 256 tokens. In the newly introduced code generation setting, DGA achieves \textbf{45.9\%} on \textbf{MBPP}, \textbf{3.1} points above the best baseline and \textbf{5.4} points above the base model.
These results suggest that by modeling policy optimization as a variational Gibbs alignment problem, DGA obtains a robust and generalized policy with plain direct sampling, even in code domains where structural correctness is paramount.

\begin{table*}[t]
\centering
\caption{
Performance comparison of \textbf{DGA (Ours)} with existing dLLM RL methods across logical, mathematical, and coding benchmarks. All methods use \texttt{LLaDA-8B-Instruct} as the base model and share the rollout budget of each task.
Results are reported as \textbf{Pass@1 (\%)}. The generation length is set to 256 for all tasks, with an additional 512 setting for math tasks.
Top performance is \textbf{bolded}.
Gray-shaded rows indicate the proposed method; \textit{Improvement} is the gain of DGA over the base model.
}
\label{tab:main_results}
\resizebox{\textwidth}{!}{%
\begin{tabular}{lcccccccc}
\toprule
\multirow{2}{*}{\textbf{Method}} & \multicolumn{1}{c}{\textbf{Sudoku}} & \multicolumn{1}{c}{\textbf{Countdown}} & \multicolumn{2}{c}{\textbf{GSM8K}} & \multicolumn{2}{c}{\textbf{Math500}} & \multicolumn{1}{c}{\textbf{HumanEval}} & \multicolumn{1}{c}{\textbf{MBPP}} \\
\cmidrule(lr){2-2} \cmidrule(lr){3-3} \cmidrule(lr){4-5} \cmidrule(lr){6-7} \cmidrule(lr){8-8} \cmidrule(lr){9-9}
 & 256 & 256 & 256 & 512 & 256 & 512 & 256 & 256 \\
\midrule
LLaDA-8B-Instruct & 6.9 & 17.6 & 76.6 & 80.0 & 33.0 & 35.8 & 32.9 & 40.5 \\
+ Diffu-GRPO & 16.5 & 23.0 & 79.7 & 81.3 & 36.2 & \textbf{39.4} & 35.4 & 39.7 \\
+ VRPO & 8.7 & 18.0 & 79.7 & 81.1 & 32.2 & 37.2 & 35.4 & 42.8 \\
+ wd1 & 57.4 & 59.0 & 78.5 & 78.8 & 33.4 & 36.4 & \textbf{36.0} & 42.4 \\
+ d-TreeRPO & 57.3 & 32.0 & 77.9 & 80.4 & 34.8 & 36.4 & -- & -- \\
\midrule
\rowcolor{oursbg}
\textbf{+ DGA (Ours)} & \textbf{91.6} & \textbf{76.6} & \textbf{82.9} & \textbf{83.4} & \textbf{36.6} & 38.2 & 34.8 & \textbf{45.9} \\
\rowcolor{oursbg}
\textit{Improvement} & \textcolor{gaincolor}{(+84.7)} & \textcolor{gaincolor}{(+59.0)} & \textcolor{gaincolor}{(+6.3)} & \textcolor{gaincolor}{(+3.4)} & \textcolor{gaincolor}{(+3.6)} & \textcolor{gaincolor}{(+2.4)} & \textcolor{gaincolor}{(+1.9)} & \textcolor{gaincolor}{(+5.4)} \\
\bottomrule
\end{tabular}%
}
\vspace{-10pt}
\end{table*}

\subsection{Training Stability \& Convergence Analysis}
\label{subsec:stability}
To assess optimization stability and convergence, we train DGA and \textbf{Diffu-GRPO} on \textit{GSM8K} for the full budget of 61,440 rollouts and track validation accuracy on the development split, policy entropy, and normalized training reward.

\begin{figure}[t]
    \centering
    \includegraphics[width=\linewidth]{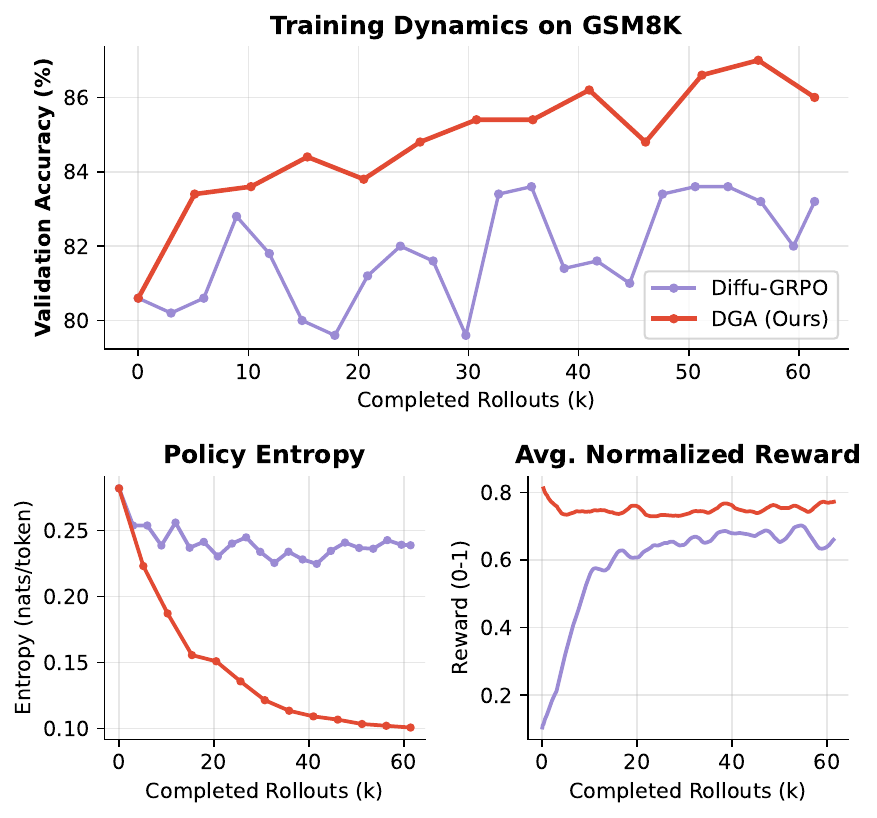} 
    \caption{
    \textbf{Training Dynamics on GSM8K (61,440 rollouts).} 
    \textbf{DGA (Red)} improves validation accuracy from 80.6\% to 87.0\%, while \textbf{Diffu-GRPO (Purple)} peaks at 83.6\%. 
    Policy entropy (mean nats per token) decreases smoothly under DGA, and its normalized reward stays at 0.73--0.81 throughout training.
    }
    \label{fig:training_dynamics}
    \vspace{-10pt}
\end{figure}

As illustrated in Figure~\ref{fig:training_dynamics}, DGA improves steadily over the whole budget. 
Its validation accuracy rises from 80.6\% to a peak of \textbf{87.0\%}, above the best Diffu-GRPO checkpoint (83.6\%) at every evaluation from 15k rollouts on, while Diffu-GRPO fluctuates between 79.6\% and 83.6\%. 
DGA's normalized reward stays between 0.73 and 0.81 from the start, whereas Diffu-GRPO first has to learn the answer format and only reaches 0.6--0.7 after about 15k rollouts. 
The policy entropy of DGA decreases smoothly from 0.28 to 0.10 nats per token without abrupt drops, showing that the policy concentrates on high-reward solutions gradually while accuracy keeps improving; this confirms that our energy-based objective balances exploration and exploitation.

\section{In-depth Analysis}

\subsection{Analysis of Learned Energy Landscape}
\label{subsec:energy_analysis}

To validate the semantic meaningfulness of the learned energy function $E_\phi(x, q)$, we investigate whether the continuous energy landscape effectively captures the underlying discrete reward structure. 
In standard dLLM RL, the ground-truth reward $R(x, q)$ is typically sparse and non-differentiable (e.g., binary outcomes from a verifier), which often leads to high-variance gradient estimates. The core premise of DGA is that the energy function should act as a smooth, dense proxy for solution quality, where lower energy corresponds to higher correctness. 
To verify this, we sample $N=2,000$ trajectories (250 development prompts, 8 samples each, temperature 0.9) from the final DGA policy on \textit{GSM8K} and score them with its energy model. We visualize the distribution of their energy scores against their ground-truth correctness labels to assess the alignment between the learned manifold and the task objective.

\begin{figure}[t]
    \centering
    \includegraphics[width=\linewidth]{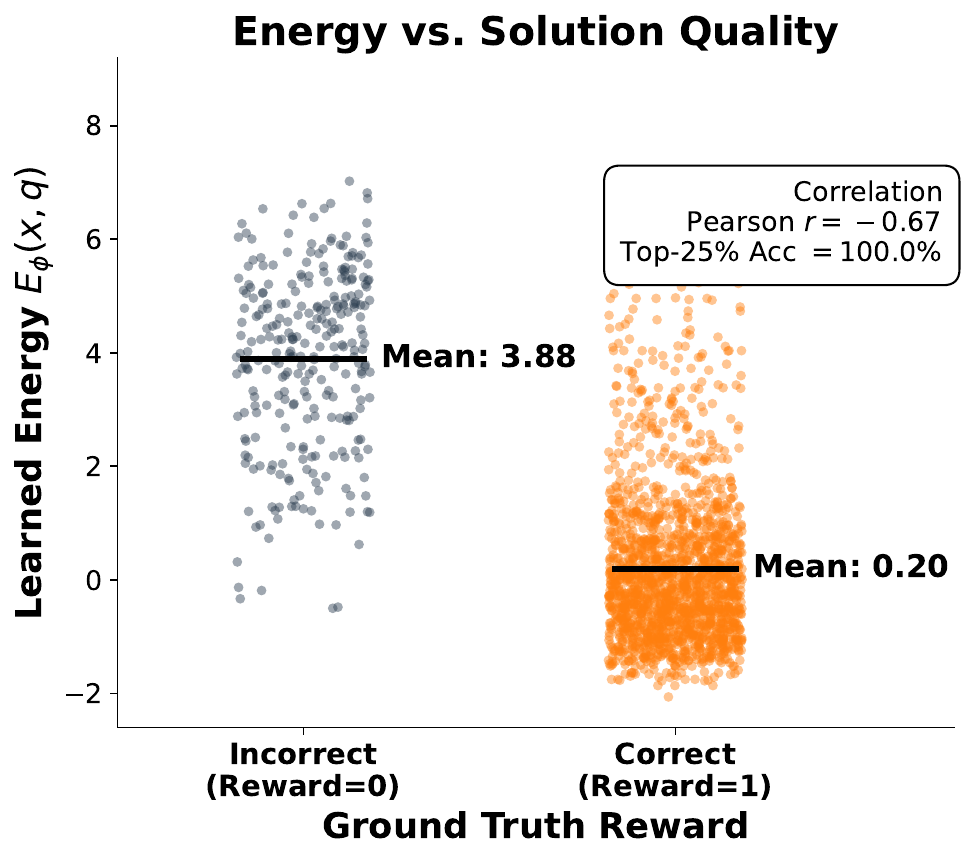} 
    \caption{
    \textbf{Energy Score Distribution vs. Ground Truth Reward.} 
    The plot reveals a distinct separation between incorrect samples (gray, Mean Energy $= 3.88$) and correct samples (orange, Mean Energy $= 0.20$). 
    }
    \label{fig:energy_scatter}
    \vspace{-10pt}
\end{figure}

\begin{table*}[h]
\centering
\caption{
\textbf{Ablation Study on GSM8K.} 
We report Pass@1 Accuracy at 512 tokens, the standard deviation of the mean training reward over the second half of training ($\sigma_R$), and the Mean Effective Sample Size (ESS/$K$ of the Gibbs weights).
The \textbf{Full DGA} row aligns with our main results. 
Weight clipping has the largest effect on GSM8K (-1.1), and adding the masked KL reduces accuracy (-0.5).
}
\label{tab:ablation}
\resizebox{\textwidth}{!}{%
\begin{tabular}{lccccc}
\toprule
\textbf{Method Variant} & \textbf{GSM8K Acc.} & \textbf{$\Delta$ Acc.} & \textbf{Reward Std ($\sigma_R$)} & \textbf{Mean ESS} & \textbf{Failure Mode} \\
\midrule
\rowcolor{oursbg}
\textbf{Full DGA (Ours)} & 83.4 & - & 0.048 & 93.5\% & \textit{None} \\
\midrule
w/o Energy Model & 83.6 & +0.2 & 0.044 & 96.5\% & \textit{None} \\
+ Masked KL ($\lambda=0.05$) & 82.9 & \textcolor{red}{-0.5} & 0.048 & 91.3\% & \textit{None} \\
w/o Weight Clipping & 82.3 & \textcolor{red}{-1.1} & 0.049 & 93.4\% & \textit{None} \\
\bottomrule
\end{tabular}%
    }
\vspace{-5pt}
\end{table*}

As shown in Figure~\ref{fig:energy_scatter}, the energy model exhibits strong semantic alignment. 
Incorrect solutions (gray) concentrate at high energy ($\mu = 3.88$), while correct ones (orange) fall into a low-energy basin ($\mu = 0.20$), yielding a clear separation. 
Energy also correlates strongly with correctness (Pearson $r=-0.67$), and the lowest-energy quartile achieves \textbf{100.0\%} accuracy, compared with 86.0\% over all trajectories. 
This explains the stability in Section~\ref{subsec:stability}: a smooth energy landscape provides dense learning signals under sparse rewards, steering the policy toward the correctness mode.

\subsection{Ablation Study}
\label{subsec:ablation}

To verify the contribution of each component in the proposed DGA framework, we perform a ``leave-one-out'' ablation study on the \textit{GSM8K} dataset. Every variant uses the seed, data order and 240-iteration schedule of the full model and changes one setting:
(1) \textbf{w/o Energy Model}: Setting $\lambda_E=0$ in Eq.~\eqref{eq:score}, so that the weights are computed from the verifier reward alone;
(2) \textbf{+ Masked KL}: Adding the local trust region constraint with $\lambda=0.05$ in Eq.~\eqref{eq:final_loss} (DGA uses $\lambda=0$);
(3) \textbf{w/o Weight Clipping}: Removing the energy clipping and the sign constraint of Eq.~\eqref{eq:clipping}.

Table~\ref{tab:ablation} summarizes the performance in terms of Pass@1 accuracy, reward stability ($\sigma_R$), and effective sample size (ESS).

\textbf{Analysis of Components.}
Weight clipping is the most important component on GSM8K: removing it lowers accuracy by 1.1 points. Adding the masked KL constraint lowers accuracy by 0.5 points and the effective sample size from 93.5\% to 91.3\%, consistent with our choice of $\lambda=0$. All variants train stably ($\sigma_R \le 0.049$).
The energy model is most valuable where the verifier provides no contrast. On Countdown and Sudoku, 32\% and 11\% of training groups contain no correct rollout, and there the energy is the only signal that distinguishes rollouts: removing it lowers test accuracy from 76.6\% to 71.1\% on Countdown and from 91.6\% to 90.3\% on Sudoku, confirming that the energy function acts as a \textit{dense smoothing operator} over sparse discrete rewards.

\subsection{Computational Efficiency Analysis}
\label{subsec:efficiency}
Beyond generation quality, RL overhead is a key bottleneck for scaling dLLMs. 
Tree-search methods such as d-TreeRPO build rollout trees with branching factor $B$ and height $H$ to estimate advantages, which increases compute and memory usage. 
In contrast, DGA casts alignment as variational distribution matching and trains on sample batches without maintaining tree states. 
We quantify this on \textit{GSM8K} with NVIDIA B200 GPUs, reporting training hours, relative cost, peak GPU memory, throughput, and the inference protocol used for the final results.

\begin{table}[h]
\centering
\caption{\textbf{Computational Efficiency.}
All methods train \texttt{LLaDA-8B} on GSM8K with the same budget of 61,440 rollouts (Diffu-GRPO and DGA on 4 GPUs, d-TreeRPO on 2).
\textbf{Rel.\ Cost} is GPU-hours normalized to Diffu-GRPO; throughput is generated tokens per second per GPU.
DGA reaches its results with direct sampling and the shortest training time.}

\label{tab:efficiency}
\resizebox{\linewidth}{!}{%
\begin{tabular}{lccccc}
\toprule
\textbf{Method} & \textbf{Time (Hours)} & \textbf{Rel. Cost} & \textbf{Memory (GB)} & \textbf{Throughput} & \textbf{Inference Protocol} \\
\midrule
Diffu-GRPO & 9.0 & 1.00$\times$ & 55.1 & 121 tok/s & Direct Sampling \\
d-TreeRPO & 14.5 & 0.80$\times$ & 84.5 & 152 tok/s & Direct Sampling \\
\midrule
\rowcolor{oursbg}
\textbf{DGA (Ours)} & \textbf{7.4} & 0.82$\times$ & 73.5 & 148 tok/s & \textbf{Direct Sampling} \\
\bottomrule
\end{tabular}%
}
\vspace{-5pt}
\end{table}

\textbf{Efficiency--Performance Trade-off.}
As summarized in Table~\ref{tab:efficiency}, DGA offers a strong balance between efficiency and accuracy. 
Compared to the tree-based baseline d-TreeRPO, DGA finishes training \textbf{2$\times$} faster (7.4h vs.\ 14.5h) and uses \textbf{13\%} less peak memory (73.5 GB vs.\ 84.5 GB), since d-TreeRPO must store and backpropagate through the rollout tree. 
Relative to Diffu-GRPO, DGA trains in less wall-clock time (7.4h vs.\ 9.0h) at \textbf{0.82$\times$} the GPU cost, while delivering a clear gain (+2.1 on GSM8K at 512 tokens). 
Importantly, DGA achieves these results with standard \textbf{Direct Sampling} at inference, avoiding costly test-time tree search and thus remaining practical under strict latency constraints.

\section{Conclusion}
We propose \textbf{Diffusion-Gibbs Alignment (DGA)}, which formulates RL for diffusion LLMs as variational distribution matching. 
A learned energy function approximates the optimal Gibbs policy, avoiding intractable marginals and enabling stable optimization without evaluating sequence log-probabilities. 
Across reasoning, math, and code, DGA achieves the best results on Sudoku, Countdown, GSM8K, Math500 and MBPP at matched rollout budgets, trains $2\times$ faster than the tree-based d-TreeRPO with \textbf{13\%} less memory, and uses direct-sampling inference.

\section{Limitations}
First, while DGA eliminates the need for costly test-time tree search, training the auxiliary energy function requires a second adapter and additional GPU memory compared to simpler baselines like Diffu-GRPO.
Second, our experimental evaluation is currently limited to the LLaDA-8B backbone on reasoning and coding tasks, leaving the scalability of DGA to larger parameter scales and open-ended generation domains for future investigation.
Finally, although we employ weight clipping to ensure numerical stability, the reliance on self-normalized importance sampling may still face challenges with high variance if the proposal distribution diverges significantly from the optimal Gibbs target in highly complex search spaces.

\section{Acknowledgments}
This work was supported in part by the National Natural Science Foundation of China (NSFC) under Grant 62276283, in part by the China Meteorological Administration's Science and Technology Project under Grant CMAJBGS202517, in part by Guangdong-Hong Kong-Macao Greater Bay Area Meteorological Technology Collaborative Research Project under Grant GHMA2024Z04, in part by Fundamental Research Funds for the Central Universities, Sun Yat-sen University under Grant 23hytd006 and 23hytd006-2,  in part by Guangdong Provincial High-Level Young Talent Program under Grant RL2024-151-2-11, and in part by the Key Development Project of the Artificial Intelligence Institute, Sun Yat-sen University under Grant 2025RGZN009.

\bibliography{custom}

\end{document}